\documentclass{article}
\usepackage{spconf,amsmath,graphicx,hyperref}
\usepackage{arydshln}
\usepackage{tikz}
\usepackage{multirow}
\usepackage{adjustbox}

\usetikzlibrary{calc,spy}
\newcommand{\autospy}[8]{%
\begin{tikzpicture}[
    spy using outlines={
        rectangle,
        magnification=#2,
        size=#3,
        connect spies,
        every spy on node/.style={draw=#8,thin},
        every spy in node/.style={draw=#8,thin},
        every spy connection path/.style={draw=#8,thin}
    },#8
]	
    \node[inner sep=0pt] (img) {\includegraphics[width=#6]{#1}};
    
    \coordinate (zoomcenter) at (#4,#5);

    \ifnum#7=0
        \spy on (zoomcenter) in node [left,fill=white] 
            at ({(#3)+(-0.5)*(#6)}, {(0.5)*(#3)+(-0.5)*(#6)});
    \else\ifnum#7=1
        \spy on (zoomcenter) in node [left,fill=white] 
            at ({(0.5)*(#6)}, {(0.5)*(#3)+(-0.5)*(#6)});
    \else\ifnum#7=2
        \spy on (zoomcenter) in node [left,fill=white] 
            at ({(0.5)*(#6)}, {(-0.5)*(#3)+(0.5)*(#6)});
    \else
        \spy on (zoomcenter) in node [left,fill=white] 
            at ({(#3)+(-0.5)*(#6)}, {(-0.5)*(#3)+(0.5)*(#6)});
    \fi\fi\fi

\end{tikzpicture}%
}

\newcommand{\eg}{\textit{e}.\textit{g}.}
\newcommand{\ie}{\textit{i}.\textit{e}.} 

\title{Co-Optimizing Watermarking and RAWtoRGB Rendering}

\name{Pierre Helas$^{\star}$, \qquad William Guicquero$^{\star}$, \qquad William Puech$^{\dagger}$}
\address{$^{\star}$ CEA-Leti, Univ Grenoble-Alpes, Grenoble,  France \\
         $^{\dagger}$ LIRMM, Univ Montpellier, CNRS, Montpellier, France}

\begin{document}
\ninept
\maketitle
\begin{abstract}
This paper introduces a novel co-optimized framework for embedding watermarks during the RAWtoRGB rendering process, leveraging the stylistic degrees of freedom inherent in image signal processing (ISP) pipelines. Unlike conventional watermarking, our method actively integrates watermark embedding into the rendering stage, improving the trade-off between invisibility and robustness. By combining pre-trained deep learning compact ISP (SYENet and GRENet) and proven watermark embedding methods (StegaStamp and Invismark), we demonstrate that beyond preserving the watermark integrity it also enhances rendering performance qualitatively compared to baselines, while maintaining or even enhancing robustness. Multiple simulation experiments across selected models confirm that this approach mitigates visual artifacts, achieving up to +1.82dB PSNR, +9.3 MUSIQ, -0.95~CIEDE2000 while preserving message bit accuracy against model associated attacks (JPEG, Crop, Rotation, Combined). This offers a holistic solution for secured, high-quality image generation from raw data.
\end{abstract}
\section{Introduction}
\label{sec:intro}

The rapid evolution of digital imaging has revolutionized the creation, processing, and distribution of images. However, this progress has come with a significant number of new vulnerabilities, stemming from image manipulation, unauthorized reuse, and copyright infringement. As a result, ensuring the security, integrity and authenticity of visual content has emerged as a critical challenge, requiring robust solutions to protect intellectual property and verify media data provenance. In particular, deep learning-based image processing solutions have recently revolutionized two distinct yet well-established signal processing tasks: image rendering and watermarking. On the one hand, conventional sequential rendering ISP pipelines (comprising demosaicing, denoising, and color correction~\cite{processingpipeline}) have shifted toward end-to-end RAWtoRGB deep learning frameworks~\cite{ZRR,microisp}, leading to unprecedented improvement in image quality. For instance, state-of-the-art models such as ISPDiffuser~\cite{ispdiff} can now generate DSLR-quality RGB images from noisy smartphone imager data. Moreover, lightweight architectures such as SYENet~\cite{SYENet} or GRENet~\cite{GRENet} have even emerged to enhance portability while maintaining image quality. On the other hand, image watermarking, which aim at embedding message in images in a robust and invisible manner, has evolved from spatial and spectral-based classical methods~\cite{steganobook,spreadspectrum}, to deep learning-based approaches that enable more robust and adaptive watermarks. Pioneered by HiDDeN~\cite{hidden}, recent models as StegaStamp~\cite{StegaStamp} or Invismark~\cite{invismark} now achieve near-imperceptibility with high robustness against a wide range of image modifications.\newpage

\begin{figure}[t!]
\centering
\includegraphics[width=0.87\linewidth]{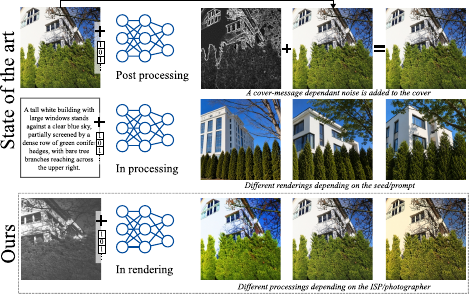}
\caption{Introduction of a new degree of freedom for watermark.}
\label{fig:1}
\end{figure}

While these two image processing tasks have advanced independently, their convergence presents a unique and compelling opportunity. Indeed, existing watermarking solutions often treat the task as a post-processing step where an adapted noise is added onto an already processed image as shown in Fig.~\ref{fig:1}. However, this approach limits the flexibility of watermarking as the output must remain visually indistinguishable from the input. Meanwhile, deep learning has also spurred the rise of generative models~\cite{synthID}, which aim to synthesize images from given distributions (\eg, via text prompts). In such cases, the degrees freedom in semantic latent spaces are significantly greater, providing larger room for watermark embedding, as there are no strong pixel-to-pixel visual constraints~\cite{treerings,stablesignature}. 

Investigating the intersection of these two paradigms, our work proposes a novel hybrid approach that leverages the stylistic flexibility inherent in the RAWtoRGB rendering process, while adhering to the sole constraint of using raw input data from an image sensor. Given that rendering can produce multiple valid images from the same scene to meet aesthetic preferences~\cite{computationalphotography}, our approach leverages these degrees of freedom to embed watermarks without noticeable artifacts.
Furthermore, the integration at this processing level ensures no possible data leakage, as the watermark is embedded directly within the pipeline rather than applied to an existing cover image. Prior work, such as~\cite{prnu} has tried to conjugate rendering and traceability but only in a passive way. To the best of our knowledge, RAWIW~\cite{rawiw} and DRAW \cite{DRAW} are the only work exploring the integration of watermarking with RAW image processing. However, their rigid separation of rendering and watermarking stages fails to exploit the new degrees of freedom introduced by our method.

 

This paper introduces the first framework to jointly optimize  RAWtoRGB and image watermarking. Through systematic evaluation in a couple of configurations and models, we demonstrate that the rendering process itself can serve as a novel medium for embedding messages, without compromising visual quality or robustness.

\newpage



\section{Proposed study on Watermarked RAWtoRGB}

\begin{figure}[h]
\includegraphics[width=\linewidth]{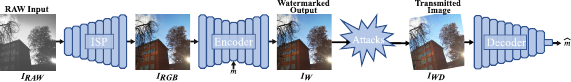}
\caption{Representation of the sequential framework used.}
\label{fig:2}
\end{figure}

To explore the integration of watermarking into the image rendering process, we designed the experiment illustrated in Fig.~\ref{fig:2}. Our approach combines pre-trained models for RAWtoRGB rendering (referred to as Image Signal Processors, or ISPs) with watermark encoders and decoders in a sequential pipeline. 
The ISP transforms RAW image data, $I_{RAW}$, into a 3-channel RGB image, $I_{RGB}$, optimized for display and the Human Visual System (HVS). This rendered image, $I_{RGB}$, is then fed into the encoder, which embeds a random binary message, $m$, producing the watermarked image, $I_{W}$. The watermarked image undergoes a noise layer (simulating a transmission channel with potential attacks) to generate $I_{WD}$ which is then fed into the Decoder to retrieve $m$. By adopting this sequential pipeline rather than an end-to-end approach (\ie, without the intermediate $I_{RGB}$ representation), we can leverage specialized and pre-trained models for both rendering and watermarking and also analyze how $I_{RGB}$ evolves under such a joint framework and how it shifts from a HVS-RGB distribution to prepare for $m$ embedding.

\subsection{Image rendering ground truth target}

Traditional post-processing watermarking (Fig.~\ref{fig:1}) requires the watermarked image to closely resemble the cover for self-supervised training and invisibility validation. In contrast, our approach does not impose this constraint, as $I_{RAW}$ lacks a direct visual correspondence to either $I_W$ or $I_{RGB}$. RAWtoRGB tasks typically use supervised learning~\cite{ZRR} to map noisy smartphone imager data $I_{RAW}$ to high-quality $I_{RGB}$ images. However, datasets often exhibit misalignments or color mismatches~\cite{GRENet}. To mitigate this issue, we leverage ISPDiffuser~\cite{ispdiff}, a diffusion model pre-trained on ZRR~\cite{ZRR}, to generate aligned ground truths ($I_{RGB}^*$). Due to its high expressiveness, it provides flexibility for the watermarking task, accommodating deviations between $I_{RGB}$ and $I_{RGB}^*$.
 

\subsection{Model training configurations}

To analyze model behavior in the dual watermarking-rendering task, we evaluate multiple training configurations. The Initial Baseline \textbf{(IB)} uses pre-trained, off-the-shelf models without fine-tuning to assess raw joint performance. The Updated Baseline \textbf{(UB)} trains the model in a self-supervised manner on $I_{RGB}$, adapting the watermark embedding and decoding to the dataset’s domain for a fairer robustness comparison than \textbf{(IB)}. In the Trained ISP with Frozen Watermark \textbf{(TF)} configuration, we focus on how the ISP prepares the image for watermark embedding while keeping the watermark model fixed. Conversely, the Frozen ISP with Trained watermark \textbf{(FT)} configuration examines how the watermark encoder embeds the message $m$ while mapping $I_{RGB}$ to $I_{RGB}^*$, with the ISP model fixed. Finally, the Trained ISP with Trained watermark \textbf{(TT)} configuration studies how both models collaborate to jointly optimize rendering and watermarking.


\subsection{Performance indicator definition}

To compare these configurations, we evaluate the robustness and invisibility of $m$ in $I_W$, focusing on understanding model interactions rather than looking optimal performance. While \textbf{(UB)} uses a distinct training approach, the other configurations share consistent protocols. We adopt loss functions and attacks from prior watermarking work to ensure fairness and reproducibility. Robustness is tested against attacks described in the literature for the selected encoder, and payload size is fixed as in prior work. Unlike post-processing schemes, we assess $I_W$ quality by comparing it to $I_{RGB}^*$ using full-reference Image Quality Assessment (IQA). \textbf{(IB)} and \textbf{(UB)} are not trained to align with $I_{RGB}^*$, but the ISP models are. For these, IQA metrics reveal how $m$ affects $I_W$. To compare all $I_W$ images, we also use no-reference IQA and visual inspection in addition to a qualitative visual inspection (\ie, focus on example images).
  

\begin{table}[b]
\caption{Description of the attacks use for robustness assessment.}
\begin{adjustbox}{width=\linewidth}
\begin{tabular}{llc}
\multicolumn{1}{c}{\textbf{Attack}} & \multicolumn{1}{c}{\textbf{Description}} & \textbf{Strength} \\ \hline
JPEG & JPEG compression with a quality $Q$ & $Q \in [100,50]$ \\
Noise & Add a Gaussian noise with a variance $\sigma$ & $\sigma \in [0,0.3]$ \\
Histo & Control Hue shift, desaturation gain and offset & as defined in~\cite{StegaStamp}  \\
Warp & Change the perspective with a $p$ pixel liberty at each corner & $p \in [0,40]$ \\
Blur & Gaussian kernel convolution with variance $\sigma$ & $\sigma \in [0,1]$ \\
Rotation & Rotate the image with an angle $\theta$ & $\theta \in [0,45]$ \\
Crop & Crop and resize the image with a ratio $r$ & $r \in [1,0.25]$ \\
Flip & Flip vertically, horizontally or both & $/$,v,h,b
\end{tabular}
\end{adjustbox}
\label{tab:2}
\end{table}

{\setlength{\tabcolsep}{1.5pt}
\begin{table*}[t!]
\caption{Objective comparison of the different configurations trained. Full-reference IQA compares the output of the ISP ($I_{RGB}$) or the output of the watermark Encoder ($I_{W}$) and the target images produced by ISPDiffuser ($I^{*}_{RGB}$). }
\begin{adjustbox}{width=\textwidth}
\begin{tabular}{ccccccccc|l|ccccccc}
 &  & \multicolumn{7}{c|}{\textbf{StegaStamp \cite{StegaStamp}} (400x400 patches)} &  & \multicolumn{7}{c}{\textbf{Invismark \cite{invismark}} (256x256 patches)} \\ \cline{3-17} 
 & \multicolumn{1}{c|}{} & \multicolumn{2}{c|}{\textbf{$I_{RGB}$}} & \multicolumn{5}{c|}{\textbf{$I_{W}$}} &  & \multicolumn{2}{c|}{\textbf{$I_{RGB}$}} & \multicolumn{5}{c}{\textbf{$I_{W}$}} \\
 & \multicolumn{1}{c|}{} & \textbf{PSNR(dB)} & \multicolumn{1}{c|}{\textbf{$\Delta$E ($\downarrow$)}} & \textbf{PSNR(dB)} & \textbf{SSIM} & \textbf{LPIPS ($\downarrow$)} & \textbf{$\Delta$E ($\downarrow$)} & \textbf{MUSIQ} & \textbf{} & \textbf{PSNR (dB)} & \multicolumn{1}{c|}{\textbf{$\Delta$E ($\downarrow$)}} & \textbf{PSNR (dB)} & \textbf{SSIM} & \textbf{LPIPS ($\downarrow$)} & \textbf{$\Delta$E ($\downarrow$)} & \multicolumn{1}{l}{\textbf{MUSIQ}} \\ \hline
\multirow{5}{*}{\rotatebox{90}{SYENet \cite{SYENet}}}  & \multicolumn{1}{c|}{\textbf{IB}} & 27.11 & \multicolumn{1}{c|}{5.00} & 26.57 & 0.932 & 0.165 & 6.83 & 34.93 &  & 26.98 & \multicolumn{1}{c|}{5.20} & 26.81 & 0.934 & 0.173 & 5.51 & 29.01 \\
 & \multicolumn{1}{c|}{\textbf{UB}} & 27.11 & \multicolumn{1}{c|}{5.00} & 26.58 & 0.939 & 0.168 & 6.29 & 34.70 &  & 26.98 & \multicolumn{1}{c|}{5.20} & 25.93 & 0.936 & 0.168 & 5.78 & 27.39 \\
& \multicolumn{1}{c|}{\textbf{TF}} & 28.10 & \multicolumn{1}{c|}{4.41} & 27.35 & 0.953 & 0.089 & 6.38 & 38.02 &  & 27.17 & \multicolumn{1}{c|}{5.29} & 27.11 & 0.938 & 0.137 & 5.14 & 25.92 \\
 & \multicolumn{1}{c|}{\textbf{FT}} & 27.11 & \multicolumn{1}{c|}{5.00} & 27.26 & 0.954 & 0.075 & 5.85 & 42.72 &  & 26.98 & \multicolumn{1}{c|}{5.20} & 27.20 & 0.946 & 0.120 & 4.98 & 28.88 \\
 & \multicolumn{1}{c|}{\textbf{TT}} & 27.06 & \multicolumn{1}{c|}{5.31} & 28.40 & 0.961 & 0.057 & 5.34 & 44.00 &  & 25.21 & \multicolumn{1}{c|}{6.13} & 28.21 & 0.949 & 0.110 & 4.28 & 28.21 \\ \hline
\multirow{5}{*}{\rotatebox{90}{GRENet \cite{GRENet}}} & \multicolumn{1}{c|}{\textbf{IB}} & 27.69 & \multicolumn{1}{c|}{5.48} & 26.96 & 0.951 & 0.095 & 7.34 & 44.68 &  & 27.43 & \multicolumn{1}{c|}{5.73} & 27.30 & 0.962 & 0.093 & 5.73 & 36.01 \\
 & \multicolumn{1}{c|}{\textbf{UB}} & 27.69 & \multicolumn{1}{c|}{5.48} & 27.12 & 0.960 & 0.096 & 6.66 & 44.63 &  & 27.43 & \multicolumn{1}{c|}{5.73} & 25.94 & 0.957 & 0.100 & 6.45 & 33.12 \\
 & \multicolumn{1}{c|}{\textbf{TF}} & 28.65 & \multicolumn{1}{c|}{4.51} & 27.27 & 0.953 & 0.057 & 6.52 & 45.21 &  & 27.44 & \multicolumn{1}{c|}{5.43} & 27.23 & 0.959 & 0.094 & 5.86 & 33.95 \\
 & \multicolumn{1}{c|}{\textbf{FT}} & 27.69 & \multicolumn{1}{c|}{5.48} & 27.58 & 0.961 & 0.066 & 5.87 & 47.88 &  & 27.43 & \multicolumn{1}{c|}{5.73} & 27.12 & 0.962 & 0.087 & 5.73 & 34.51 \\
 & \multicolumn{1}{c|}{\textbf{TT}} & 27.25 & \multicolumn{1}{c|}{7.98} & 28.30 & 0.966 & 0.059 & 5.53 & 48.65 &  & 19.86 & \multicolumn{1}{c|}{13.64} & 28.72 & 0.963 & 0.064 & 4.24 & 34.33
\end{tabular}
\end{adjustbox}
\label{tab:1}
\end{table*}}

\section{Results on Configurations Comparison}

We first outline the selected models and proposed assessment methods, which produce the results of Tab~\ref{tab:1}. We then analyze how co-optimizing the rendering with the watermark task mitigates visual artifacts introduced during $m$'s embedding. Our findings demonstrate that an invisibly embedded message can be preserved while maintaining high-quality image rendering. Finally, we show that message embedding remains robust even with custom rendering losses.

\subsection{Task-specialized pre-trained selected models}
\label{section:31}


To ensure reproducibility and provide an in-depth analysis, we evaluate combinations of two ISP models with two watermarking models. For the ISPs, we use SYENet~\cite{SYENet}, a versatile, state-of-the-art lightweight model, and GRENet~\cite{GRENet}, which excels at mitigating visual artifacts. For watermarking, we use StegaStamp~\cite{StegaStamp}, known for its robustness against physical print/scan distortions but prone to visible artifacts (using the implementation from~\cite{stegastamp-code} since original weights were withdrawn), and Invismark~\cite{invismark}, which prioritizes near-imperceptibility at the cost of robustness. While newer post-processing models like WAM~\cite{wam} may offer improved robustness or quality, their high modularity (strength factors, masks) would require additional hyperparameter tuning, making them less relevant for this initial exploratory study. In this context, StegaStamp and Invismark serve as strong representatives baselines. Robustness is evaluated using the attacks and strengths listed in Tab.~\ref{tab:2}, and selected depending on the watermark model. Image quality is assessed via PSNR, SSIM, LPIPS~\cite{lpips}, $\Delta E$~\cite{deltae}, and MUSIQ~\cite{musiq} to avoid local overfitting and unacceptable rendering artifacts. All models are trained for 10 epochs on our custom ISPDiffuser-ZRR dataset (47k train / 1.5k test samples, each with a 10-bit RAW array and corresponding 8-bit $I^*_{RGB}$). To optimize each watermark's performance, we vary image size: StegaStamp uses 400×400 patches (0.0006 bpp), Invismark uses 256×256 images (0.0015 bpp).

\newpage

\subsection{Toward artifacts free watermarks}
\label{section:32}

\begin{figure}[h]
\includegraphics[width=\linewidth]{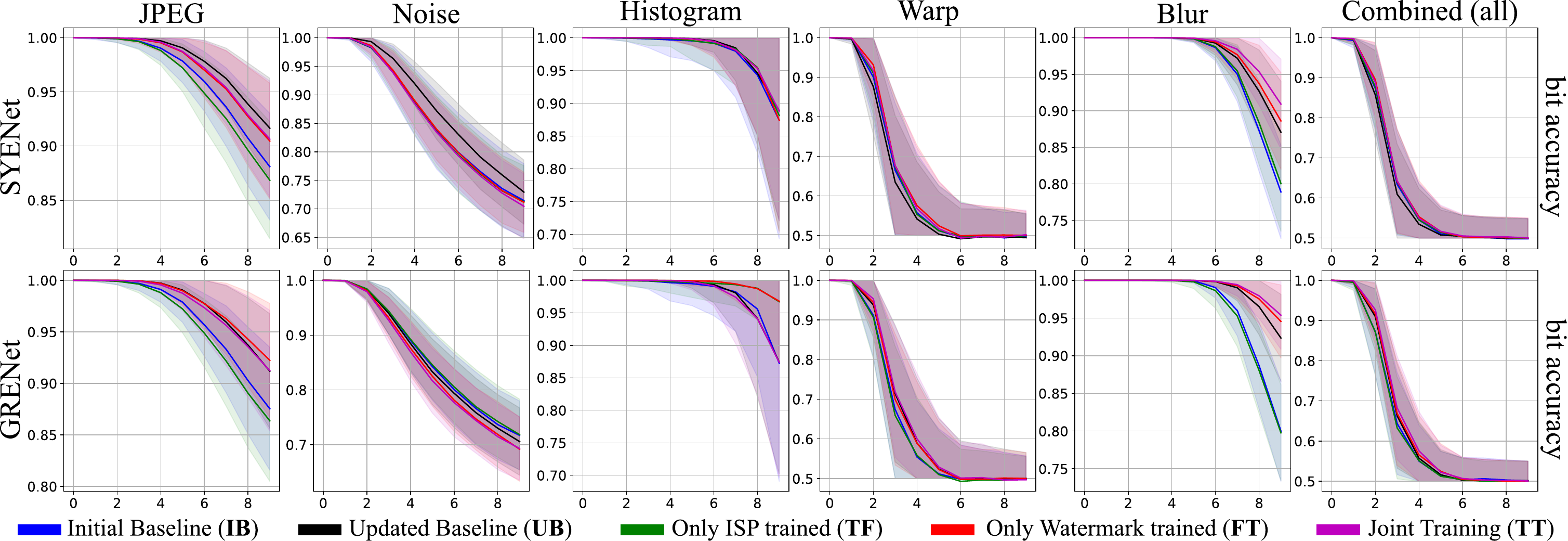}
\caption{Robustness means and std. of StegaStamp's $m$ and attacks. Abcisses are linear samples from Table~\ref{tab:2} strengths.}
\label{fig:4}
\end{figure}

Focusing first on StegaStamp, we report the bit accuracy of $I_W$ images against different attacks in Fig.~\ref{fig:4}. The training configurations involving the watermark (\textbf{(FT)} and \textbf{(TT)}) achieve similar bit accuracy across all attacks compared to \textbf{(UB)}, with a slight improvement on blur but a minor downgrade on JPEG. Notably, \textbf{(TF)} fails to improve robustness upon the baseline, likely because the ISP lacks access to $m$ and prepares the image for a general encoder behavior. \\

For the IQA metrics in Tab~\ref{tab:1}, $I_{W-\textbf{(IB)}}$ and $I_{W-\textbf{(UB)}}$ yield similar results, as their embedded messages do not significantly shift $I_{RGB}$ from the target, despite neither being trained for the rendering task. Among the different rendering configurations, \textbf{(TT)} dominates across nearly all metrics for $I_{W}$. We note that $I_{W-\textbf{(TF)}}$ and $I_{W-\textbf{(TT)}}$ achieve better metrics compared to $I_{RGB-\textbf{(IB)}}$. This suggests that, beyond embedding $m$, the encoder successfully bridges the gap with $I^{*}_{RGB}$. Interestingly, we can also observe that $I_{RGB-\textbf{(TT)}}$ is strongly degraded compared to $I_{RGB-\textbf{(IB)}}$. This degradation seems to occur because the ISP modify the $I_{RGB}$ latent space, which is no longer constrained, increasing expressivity to ease message embedding. Surprisingly, the opposite occurs with $I_{RGB-\textbf{(TF)}}$. \textbf{(TF)} ISP has no access to $m$ and must adapt to the encoder. Since this configuration is pre-trained on high-quality images, the $I_{RGB-\textbf{(TF)}}$ adaptation likely acts as a form of data augmentation, resulting in a more complex task than mere rendering.
These hypotheses are reinforced through visual inspections in Fig.~\ref{fig:5}. Comparing $I_{RGB-\textbf{(IB)}}$ and $I_{W-\textbf{(UB)}}$, specialized in their standalone tasks, to $I_{W-\textbf{(TT)}}$, we observe that localized artifacts introduced in $I_{W-\textbf{(UB)}}$ fade away in $I_{W-\textbf{(TT)}}$. Additionally, the image $I_{W-\textbf{(TT)}}$ exhibits colors closer to $I^{*}_{RGB}$ than those of $I_{RGB-\textbf{(IB)}}$, confirming that the watermark has actively contributed to the rendering task.

{\setlength{\tabcolsep}{0.5pt}
\begin{figure}[h!]
\begin{tabular}{cccccc}

\multirow{2}{*}{\rotatebox{90}{SYENet \cite{SYENet}}} &
\autospy{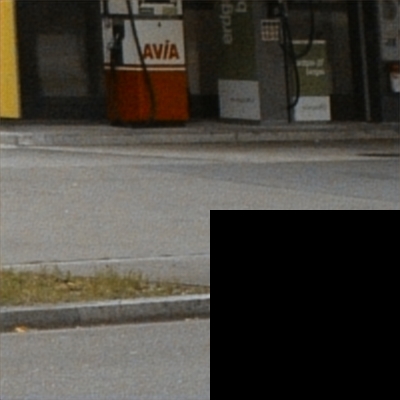}{4}{1cm}{-0.25}{0.75}{0.24\linewidth}{1}{red}&
\autospy{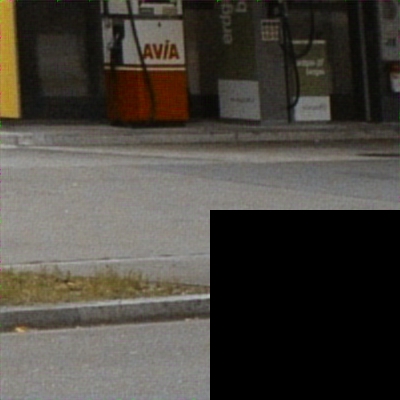}{4}{1cm}{-0.25}{0.75}{0.24\linewidth}{1}{red}&
\autospy{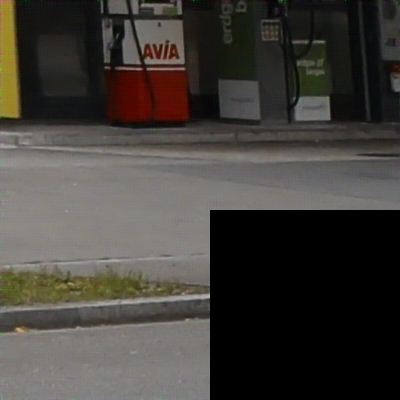}{4}{1cm}{-0.25}{0.75}{0.24\linewidth}{1}{red}&
\autospy{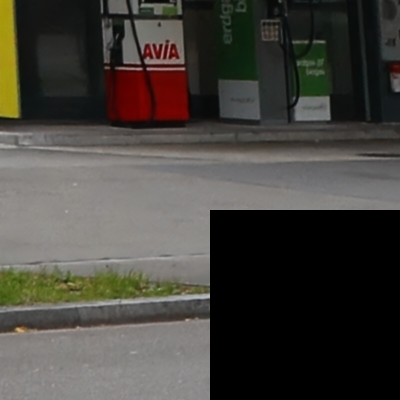}{4}{1cm}{-0.25}{0.75}{0.24\linewidth}{1}{red}\\

&
\autospy{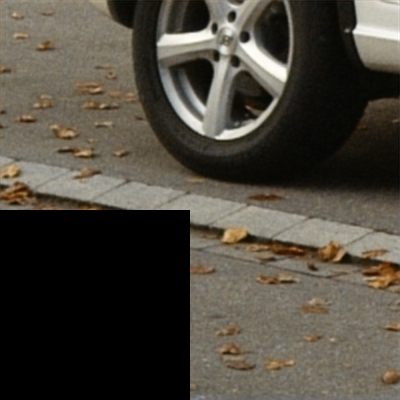}{4}{1cm}{0.05}{0.70}{0.24\linewidth}{0}{red}&
\autospy{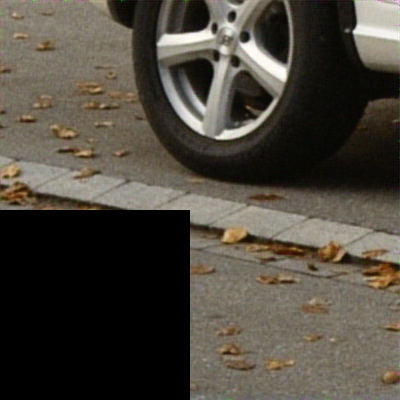}{4}{1cm}{0.05}{0.70}{0.24\linewidth}{0}{red}&
\autospy{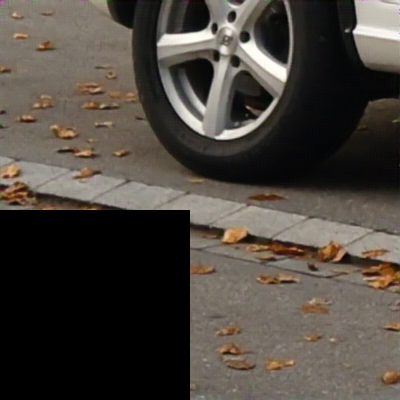}{4}{1cm}{0.05}{0.70}{0.24\linewidth}{0}{red}&
\autospy{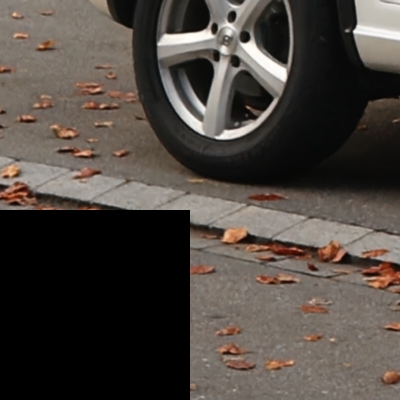}{4}{1cm}{0.05}{0.70}{0.24\linewidth}{0}{red}\\[-6pt]


\multicolumn{6}{c}{} \\

\multirow{2}{*}{\rotatebox{90}{GRENet \cite{GRENet}}} &
\autospy{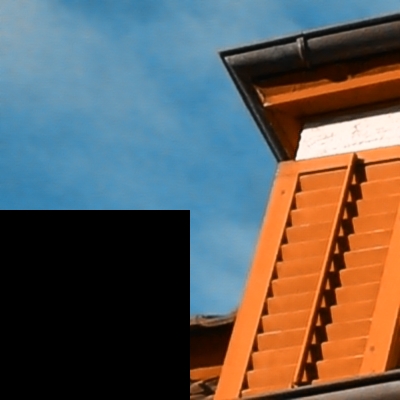}{4}{1cm}{0.50}{0.45}{0.24\linewidth}{0}{red}&
\autospy{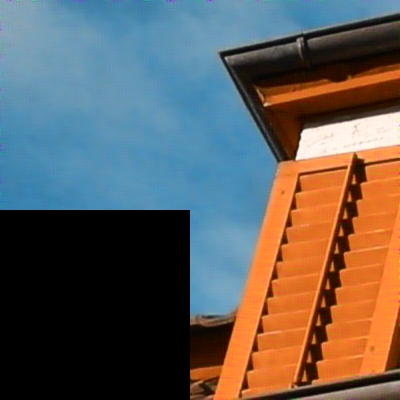}{4}{1cm}{0.50}{0.45}{0.24\linewidth}{0}{red}&
\autospy{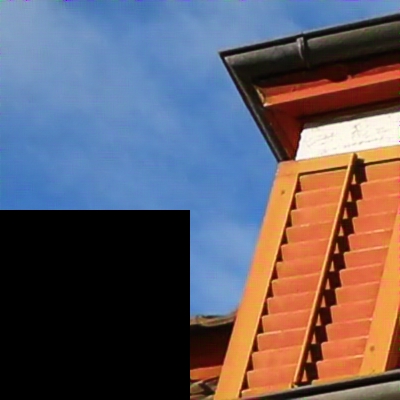}{4}{1cm}{0.50}{0.45}{0.24\linewidth}{0}{red}&
\autospy{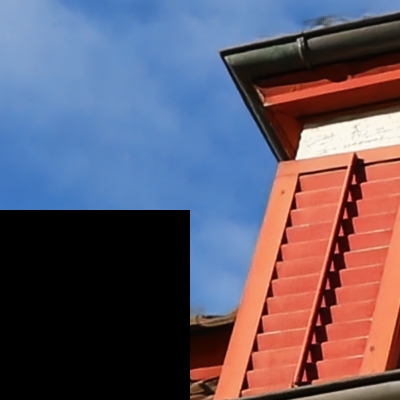}{4}{1cm}{0.50}{0.45}{0.24\linewidth}{0}{red}\\

&
\autospy{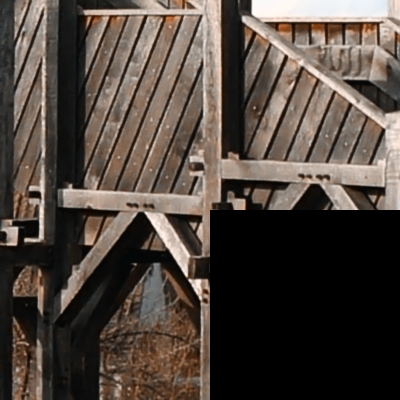}{4}{1cm}{-0.9}{0.0}{0.24\linewidth}{1}{red}&
\autospy{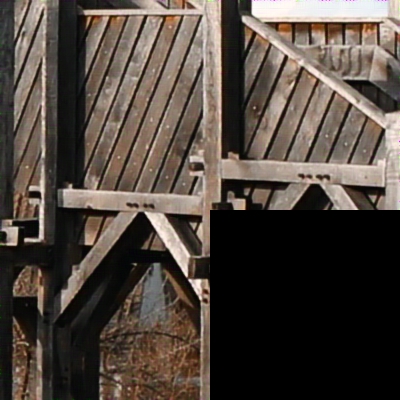}{4}{1cm}{-0.9}{0.0}{0.24\linewidth}{1}{red}&
\autospy{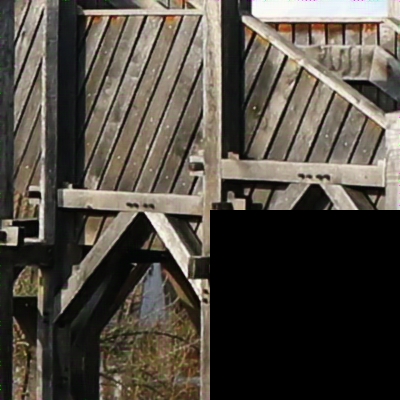}{4}{1cm}{-0.9}{0.0}{0.24\linewidth}{1}{red}&
\autospy{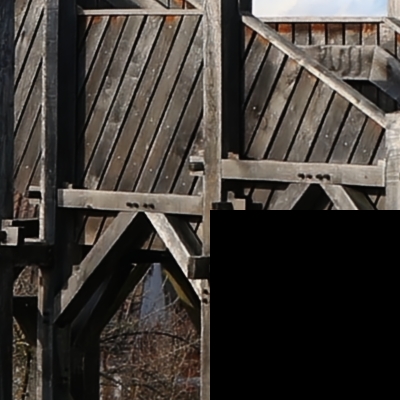}{4}{1cm}{-0.9}{0.0}{0.24\linewidth}{1}{red}\\


&
{\small $I_{RGB-\textbf{(IB)}}$} & 
{\small $I_{W-\textbf{(UB)}}$} & 
{\small $I_{W-\textbf{(TT)}}$} & 
{\small $I^{*}_{RGB}$}\\
\end{tabular}
\caption{Visual comparison of outputs with StegaStamp. \textbf{(TT)} is trained with a watermark-rendering} 
\label{fig:5}
\end{figure}
}


\subsection{Toward improved ISP rendering}
\label{section:33}

\begin{figure}[t!]
\includegraphics[width=\linewidth]{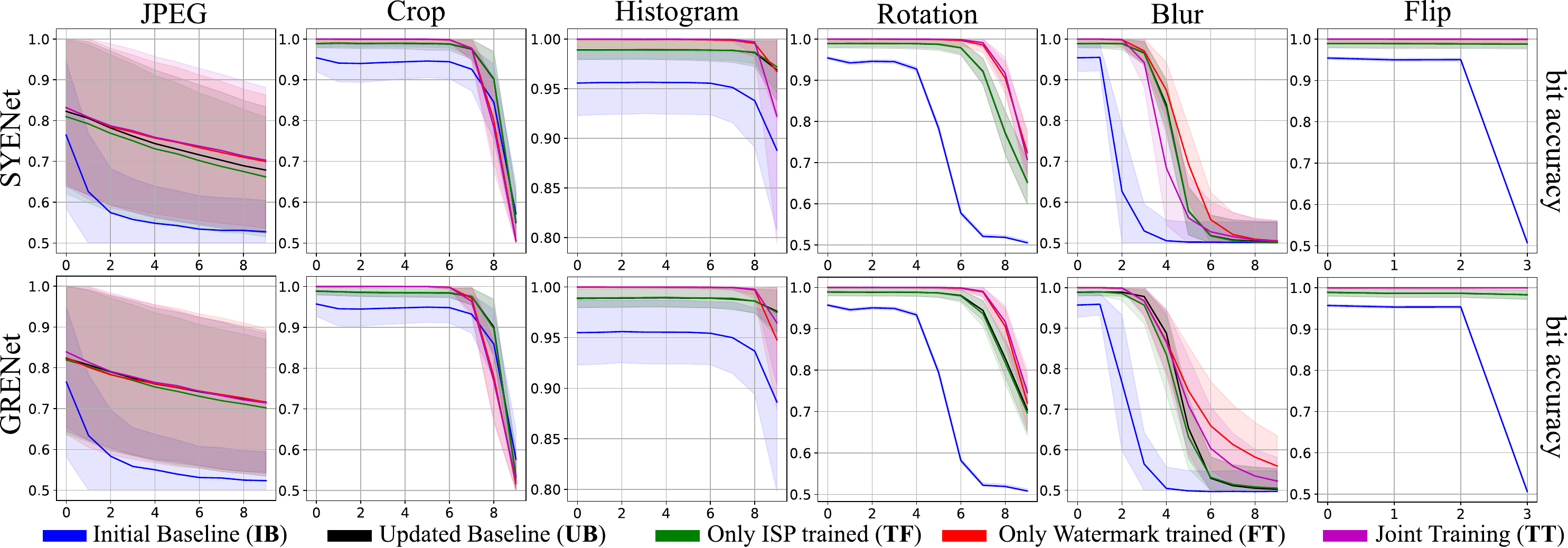}
\caption{Robustness means and std. of Invismark's $m$ and attacks. Abcisses are linear samples from Table~\ref{tab:2} strengths.}
\label{fig:6}
\end{figure}

We now evaluate the robustness of the message across InvisMark configurations in Fig.~\ref{fig:6}.
Since its original evaluation~\cite{invismark} was conducted on high-quality, noise-free generated images, whereas ours are not, the absolute values are not directly comparable to those reported by the authors. Nevertheless, the rendering-trained configurations reach the robustness of \textbf{(UB)}, and even slightly exceed it under rotation and blur attacks.
Both attenuate high-frequency components: blur by design, and rotation through interpolation. Because the message is embedded via the ISP, which intrinsically suppresses too fine details, training likely encourages the message $m$ to occupy low-frequency components. Yet, the histogram attack does not degrade bit accuracy: the ISP already applies histogram-altering operations, so the model is implicitly trained to withstand them. 

We observe that \textbf{(UB)} $m$ significantly degrades the IQA metrics of the ISP, as shown in Tab~\ref{tab:1}, in exchange for improved robustness. While the rendering task remains beneficial for full-reference IQA, is does not achieve the baseline score for MUSIQ. Notably, the strong degradation in $I_{RGB - \textbf{(TT)}}$ enables a substantial improvement in $I_{W- \textbf{(TT)}}$. Our interpretation is that the imperceptible nature of Invismark is not inherently ill-suited for rendering. However, joint training mitigates this limitation, offering greater flexibility for embedding $m$. As illustrated in Fig.~\ref{fig:7}, \textbf{(TT)} improves the overall visual aspect of the image without introducing additional distortions.

{\setlength{\tabcolsep}{0.5pt}
\begin{figure}[h!]
\begin{tabular}{ccccccc}

\multirow{2}{*}{\rotatebox{90}{SYENet \cite{SYENet}}}&
\autospy{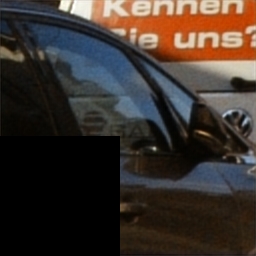}{4}{0.9cm}{0.6}{0.6}{0.22\linewidth}{0}{white}&
\autospy{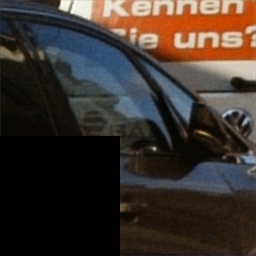}{4}{0.9cm}{0.6}{0.6}{0.22\linewidth}{0}{white}&
\autospy{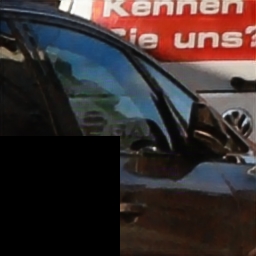}{4}{0.9cm}{0.6}{0.6}{0.22\linewidth}{0}{white}&
\autospy{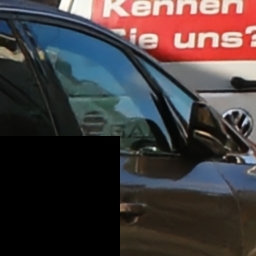}{4}{0.9cm}{0.6}{0.6}{0.22\linewidth}{0}{white}\\

&
\autospy{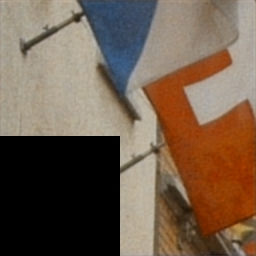}{4}{0.9cm}{0.15}{0.25}{0.22\linewidth}{0}{white}&
\autospy{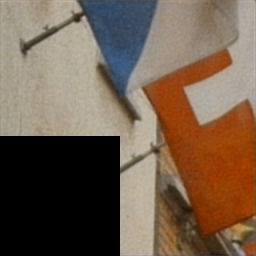}{4}{0.9cm}{0.15}{0.25}{0.22\linewidth}{0}{white}&
\autospy{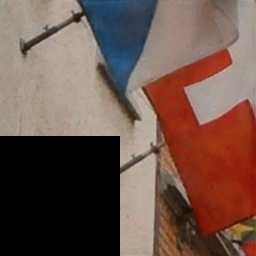}{4}{0.9cm}{0.15}{0.25}{0.22\linewidth}{0}{white}&
\autospy{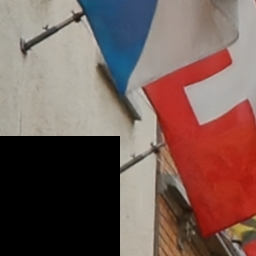}{4}{0.9cm}{0.15}{0.25}{0.22\linewidth}{0}{white}\\[-6pt]

\multicolumn{6}{c}{} \\
\multirow{2}{*}{\rotatebox{90}{GRENet \cite{GRENet}}} &
\autospy{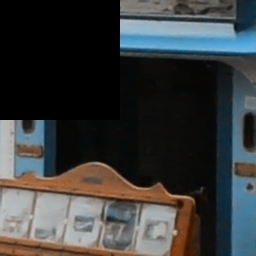}{4}{0.9cm}{0.2}{-0.4}{0.22\linewidth}{3}{white}&
\autospy{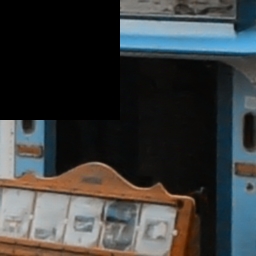}{4}{0.9cm}{0.2}{-0.4}{0.22\linewidth}{3}{white}&
\autospy{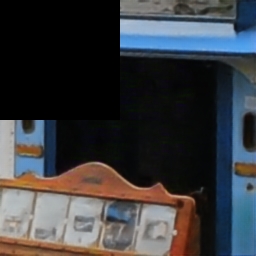}{4}{0.9cm}{0.2}{-0.4}{0.22\linewidth}{3}{white}&
\autospy{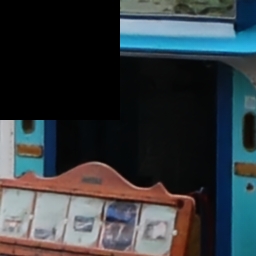}{4}{0.9cm}{0.2}{-0.4}{0.22\linewidth}{3}{white}\\

&
\autospy{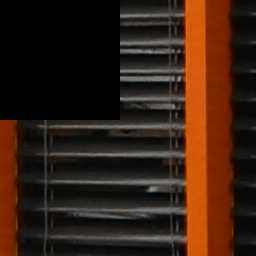}{4}{0.9cm}{0.4}{-0.4}{0.22\linewidth}{3}{white}&
\autospy{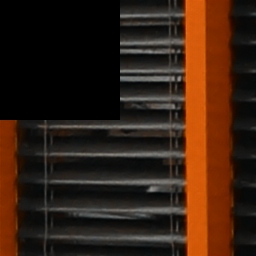}{4}{0.9cm}{0.4}{-0.4}{0.22\linewidth}{3}{white}&
\autospy{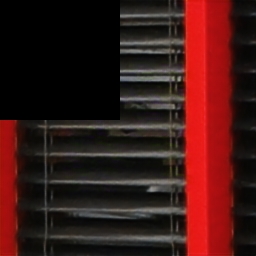}{4}{0.9cm}{0.4}{-0.4}{0.22\linewidth}{3}{white}&
\autospy{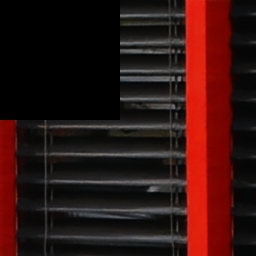}{4}{0.9cm}{0.4}{-0.4}{0.22\linewidth}{3}{white}\\[-6pt]

&
{\small $I_{RGB-\textbf{(IB)}}$} & 
{\small $I_{W-\textbf{(UB)}}$} & 
{\small $I_{W-\textbf{(TT)}}$} & 
{\small $I^{*}_{RGB}$}\\
\end{tabular}
\caption{Visual comparison of outputs with Invismark. \textbf{(TT)} is trained with a watermark-rendering task and \textbf{(UB)} with watermark task only.}
\label{fig:7}
\end{figure}
}



\subsection{Full-custom rendering losses}

\begin{figure}[h!]
\includegraphics[width=\linewidth]{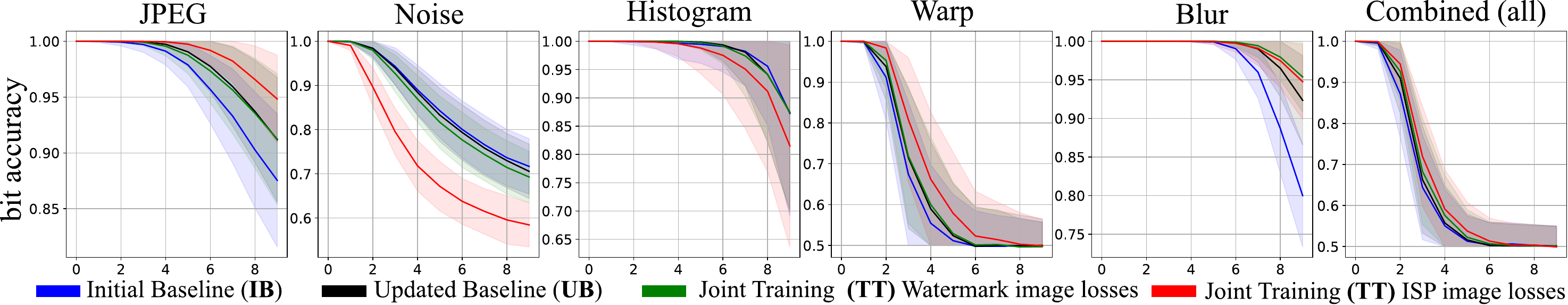}
\caption{Robustness means and std. of GRENet-StegaStamp's $m$ and attacks. Abcisses are linear samples from Table~\ref{tab:2} strengths.}
\label{fig:11}
\end{figure}

To further improve rendering and demonstrate the versatility of our approach, we replace StegaStamp’s image losses\cite{StegaStamp} with GRENet's losses~\cite{GRENet}, which are tailored to mitigate artifacts generated by the ISP. When comparing the robustness of this training configuration with previous results (see Fig.~\ref{fig:11}), we observe a distinct shift in attack specialization (between \textbf{(UB)} and \textbf{(TT)}). The watermark exhibits increased robustness under JPEG and warp attacks, but deteriorates under noise and histogram-based attacks. This resilience likely confirms that $m$ is pushed toward low-frequency components. A visual inspection of rendered images, as shown in Fig.~\ref{fig:12}, reveals that the message becomes nearly imperceptible. The images remain sharp, with no visible degradation of high-frequency content. For a similar level of robustness to that reported in  Section~\ref{section:31}, the StegaStamp watermark is now almost imperceptible. Additionally, residuals analysis (\ie, comparing $I_{W}$ with $I_{RGB}$ and $I^*_{RGB}$, since no true cover exists) showed that only the \textbf{(UB)} configuration yields a perceptible embedded message. Residuals from \textbf{(TT)} are similar to the comparison between $I_{RGB}$ with $I^*_{RGB}$. This observation supports the idea that the message is embedded within the rendering rather than being superimposed as a high-frequency noise.

{\setlength{\tabcolsep}{0.5pt}
\begin{figure}[h!]

\begin{tabular}{cccccccc}
\multicolumn{2}{c}{{\small $I_{RGB-\textbf{(IB)}}$}} & \multicolumn{2}{c}{{\small$I_{W-\textbf{(UB)}}$} } & \multicolumn{2}{c}{{\small$I_{W-\textbf{(TT)}}$}} & \multicolumn{2}{c}{{\small$I^{*}_{RGB}$}} \\
\multicolumn{2}{c}{\autospy{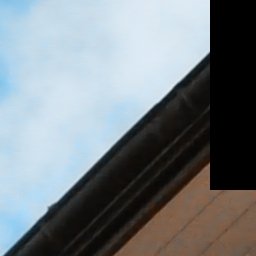}{2.5}{1cm}{-0.80}{-0.80}{0.24\linewidth}{2}{red}} & \multicolumn{2}{c}{\autospy{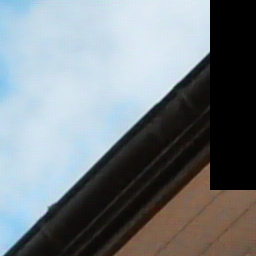}{2.5}{1cm}{-0.80}{-0.80}{0.24\linewidth}{2}{red}} & \multicolumn{2}{c}{\autospy{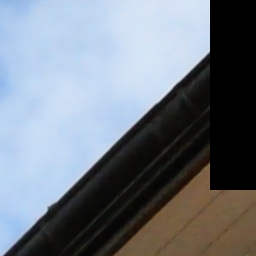}{2.5}{1cm}{-0.80}{-0.80}{0.24\linewidth}{2}{red}} & \multicolumn{2}{c}{\autospy{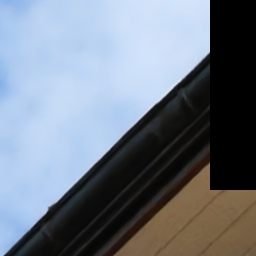}{2.5}{1cm}{-0.80}{-0.80}{0.24\linewidth}{2}{red}} \\
\includegraphics[width=0.115\linewidth]{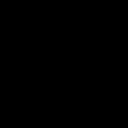}&  
\includegraphics[width=0.115\linewidth]{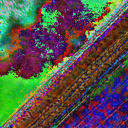}&  
\includegraphics[width=0.115\linewidth]{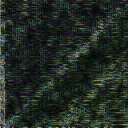}&  
\includegraphics[width=0.115\linewidth]{images/figure_12/ligne_1/128_residustar_v_236_rgb.png}&  
\includegraphics[width=0.115\linewidth]{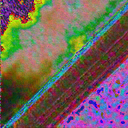}&  
\includegraphics[width=0.115\linewidth]{images/figure_12/ligne_1/128_residustar_v_236_rgb.png}&  
\includegraphics[width=0.115\linewidth]{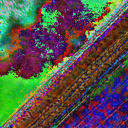}&  
\includegraphics[width=0.115\linewidth]{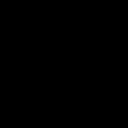}\\[-6pt]
 {\tiny res rgb}& 
 {\tiny res rgb*}& 
 {\tiny res rgb}& 
 {\tiny res rgb*}& 
 {\tiny res rgb}& 
 {\tiny res rgb*}& 
 {\tiny res rgb}& 
 {\tiny res rgb*}\\
\multicolumn{2}{c}{\autospy{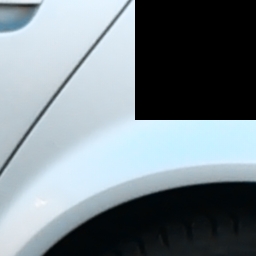}{2.5}{1cm}{-0.8}{0.0}{0.24\linewidth}{2}{red}} & \multicolumn{2}{c}{\autospy{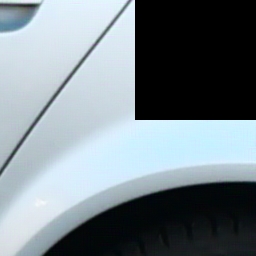}{2.5}{1cm}{-0.8}{0.0}{0.24\linewidth}{2}{red}} & \multicolumn{2}{c}{\autospy{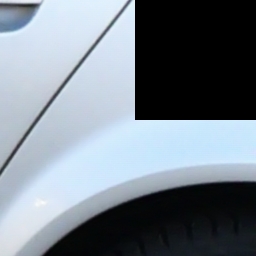}{2.5}{1cm}{-0.8}{0.0}{0.24\linewidth}{2}{red}} & \multicolumn{2}{c}{\autospy{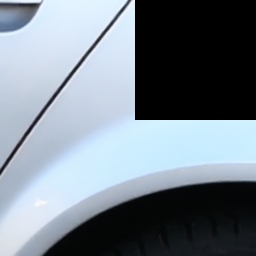}{2.5}{1cm}{-0.8}{0.0}{0.24\linewidth}{2}{red}} \\
\includegraphics[width=0.115\linewidth]{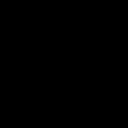}&  
\includegraphics[width=0.115\linewidth]{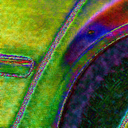}&  
\includegraphics[width=0.115\linewidth]{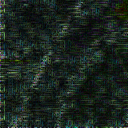}&  
\includegraphics[width=0.115\linewidth]{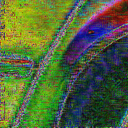}&  
\includegraphics[width=0.115\linewidth]{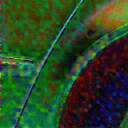}&  
\includegraphics[width=0.115\linewidth]{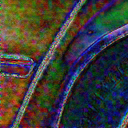}& 
\includegraphics[width=0.115\linewidth]{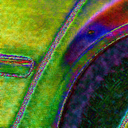}&
\includegraphics[width=0.115\linewidth]{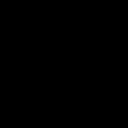}\\[-6pt]
 {\tiny res rgb}& 
 {\tiny res rgb*}& 
 {\tiny res rgb}& 
 {\tiny res rgb*}& 
 {\tiny res rgb}& 
 {\tiny res rgb*}& 
 {\tiny res rgb}& 
 {\tiny res rgb*}\\
\end{tabular}
\caption{Visual comparison of GRENet-StegaStamp \textbf{(TT)} trained with a with custom rendering losses. Residuals are computed as the difference with $I_{RGB}$ (res rgb) or with $I^*_{RGB}$ (res rgb*).}
\label{fig:12}
\end{figure}
}

\section{Conclusion}

This study bridges the gap between image rendering and watermarking by proposing a co-optimized framework that embeds messages during the RAWtoRGB conversion process, rather than as a post-processing step, \ie, after ISP operations. Our work demonstrate that joint training of ISP and Watermark models achieves the highest performance in both visual quality and message robustness. The learning configurations studied reveal collaborative versus isolated model behaviors. Notably, the watermark encoder actively contributes to improve the rendering, achieving up to +1.82dB PSNR, +9.30 MUSIQ, -0.95~$\Delta$E, demonstrating the potential of this new expressivity freedom for in-image message embedding. \\ 
\bibliographystyle{IEEEbib}
\bibliography{refs}

\end{document}